%% file: main_arxiv.tex
\pdfoutput=1
\documentclass[10pt,twocolumn,letterpaper]{article}

\usepackage[pagenumbers]{cvpr}
\input{preamble}

\renewcommand{\preprintcaptionspacing}{\vspace{-1.6em}}
\renewcommand{\generationpanelref}[1]{\cref{#1}}

\definecolor{cvprblue}{rgb}{0.21,0.49,0.74}
\usepackage[pagebackref,breaklinks,colorlinks,allcolors=cvprblue]{hyperref}
\newcommand{\subfigref}[2]{\hyperref[#1]{\ref*{#1}#2}}

\def\confName{CVPR}
\def\confYear{2027}

\title{\methodname: Structured Co-Latents for Compositional 3D Generation}
\author{\large Weihan Luo\quad Xiaoqian Liang\quad Sibo Wu\quad Huachen Gao\quad Anpei Chen\\[8pt]
Inception3D Lab, Westlake University\\[4pt]
\href{https://weihanluo.ca/tenon/}{\textcolor{cvprblue}{\texttt{https://tenon.github.io}}}}

\makeatletter
\apptocmd{\@maketitle}{\input{figures/teaser}}{}{\errmessage{Could not attach teaser}}
\makeatother

\begin{document}
\maketitle
\input{sections/01_abstract}
\input{sections/02_introduction}
\input{sections/03_related_works}
\input{sections/04_method}
\input{sections/05_experiments}

\input{sections/06_discussion}

\section*{Acknowledgments}
This work was supported by the National Natural Science Foundation of China (Grant No.~62606405).

{
    \small
    \bibliographystyle{ieeenat_fullname}
    \bibliography{main}
}

\input{sections/07_supplementary}

\end{document}

%% file: preamble.tex
\input{math_commands.tex}

\usepackage{float}
\usepackage{tabularx}
\usepackage{colortbl}
\usepackage{cuted}
\usepackage{xspace}
\usepackage{microtype}

\newcommand{\preprintcaptionspacing}{}
\newcommand{\generationpanelref}[1]{\Cref{#1}}

\definecolor{tabfirst}{rgb}{1,0.7,0.7}       % red
\definecolor{tabsecond}{rgb}{1,0.85,0.7}    % orange
\definecolor{tabthird}{rgb}{1,1,0.7}        % yellow
\definecolor{darkyellow}{rgb}{0.85,0.65,0.0}

\newcommand{\ovoxel}{\boldsymbol{f}}
\newcommand{\shapefeat}{\boldsymbol{f}^{\mathrm{shape}}}

\newcommand{\voxelcoord}{\boldsymbol{p}}

\newcommand{\dual}{\boldsymbol{v}}

\newcommand{\partlabel}{y}
\newcommand{\partfeat}{\boldsymbol{h}}
\newcommand{\structlatent}{\boldsymbol{z}}

\newcommand{\sparsestruct}{\mathcal{C}}
\newcommand{\methodname}{TENON\xspace}

%% file: math_commands.tex
\usepackage{amsmath,amsfonts,bm}

\def\eqref#1{equation~\ref{#1}}
\def\1{\bm{1}}

\DeclareMathAlphabet{\mathsfit}{\encodingdefault}{\sfdefault}{m}{sl}
\SetMathAlphabet{\mathsfit}{bold}{\encodingdefault}{\sfdefault}{bx}{n}

%% file: figures/teaser.tex
\vspace{-18pt}
\begin{minipage}{\textwidth}
\par\vspace{3pt}
\captionsetup{skip=0pt,hypcap=false}
\centering
\includegraphics[width=\linewidth]{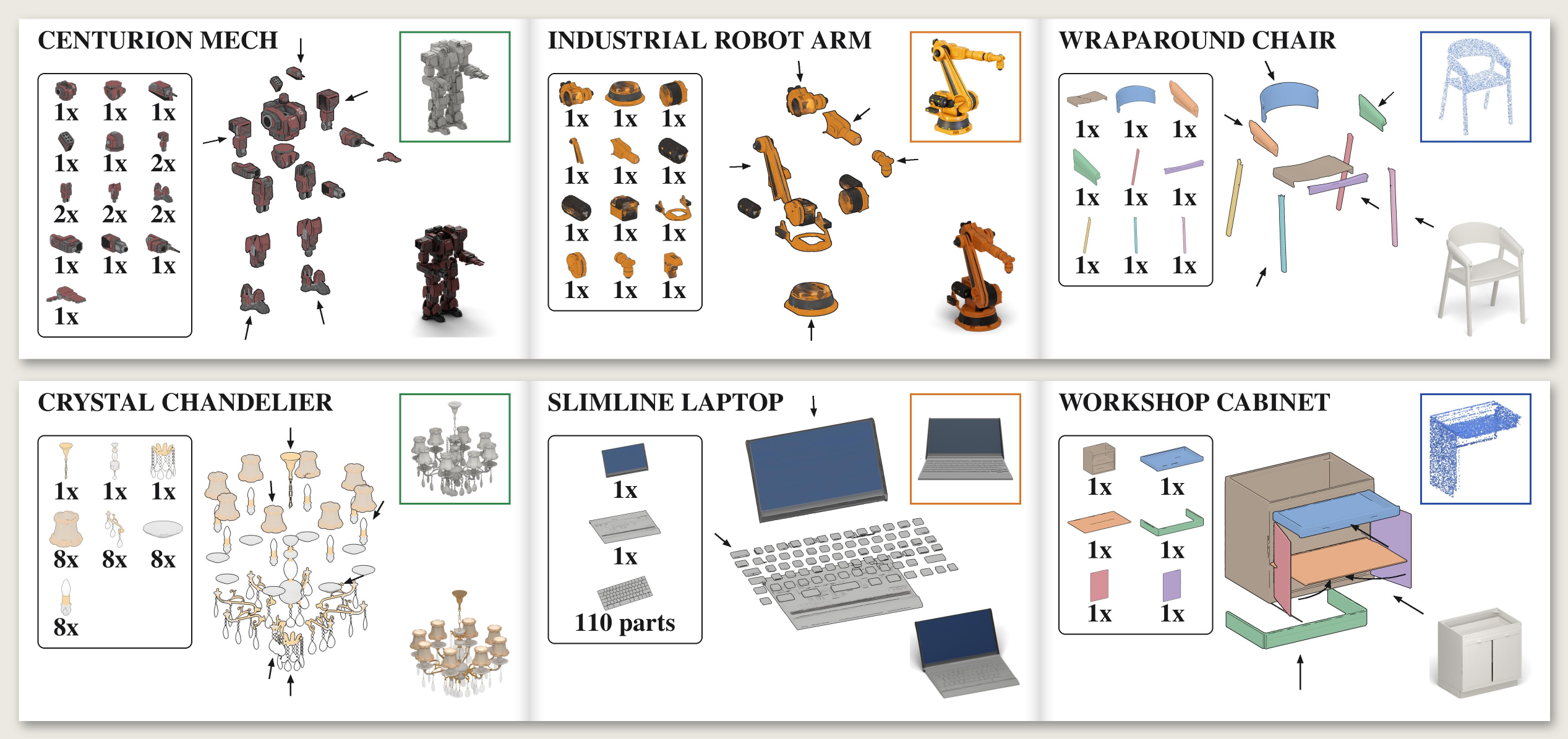}
\par\vspace{4pt}
\captionof{figure}{\textbf{Part decomposition and generation with \methodname.} Left: decomposition of an input mesh using the co-latent VAE. Middle and right: assets generated from a single image and a partial point cloud, respectively. Each panel shows the input in the upper-right inset, a part inventory, an exploded view, and the assembled asset. Similar-looking parts are grouped only in the inventory for display.}
\label{fig:teaser}
\end{minipage}\par\vspace{8pt}

%% file: sections/01_abstract.tex
\begin{abstract}
Modern 3D generative models synthesize high-fidelity shapes but typically produce monolithic meshes without explicit part structure. We present \methodname, which generates 3D assets with separate parts from a single image or a partial point cloud.
Our method uses a structured co-latent representation that jointly encodes geometry and part membership. The decoder reconstructs geometry and predicts a continuous part embedding at each active voxel. An intra-object contrastive objective supervises the embeddings independently of how the parts are numbered.
Conditional flow models learn to generate this co-latent from the input
observation.
Clustering the embeddings partitions the generated surface into
parts, allowing the decomposition granularity to be chosen afterward
without regenerating the geometry.
On our two main benchmarks, our method achieves higher segmentation accuracy than the class-agnostic segmenters 
and generates more faithful shapes and parts from a single image than the evaluated 3D part generators.
\end{abstract}

%% file: sections/02_introduction.tex
\section{Introduction}
\input{figures/paradigms}

Objects are composed of parts that determine how they can be used and
manipulated. Opening a drawer, for example, requires identifying and
grasping its handle~\citep{li2024seggrasp,li2024shapegrasp}. Editing or
animating a digital object likewise depends on access to its individual
components~\citep{chen2025partgen}. These tasks call for 3D representations
that capture both the geometry of an object and its composition.
Yet this structure must often be inferred from limited observations:
a single image or depth view reveals only the visible surfaces, leaving
its hidden geometry and the extent of its components uncertain.
Recovering an object from such observations therefore involves inferring
both its shape and how it decomposes into parts.
We study this problem by generating \emph{compositional} 3D assets from
a single image or a partial point cloud, focusing on decompositions
that reflect the object's physical components (\cref{fig:teaser}).

Modern 3D generative foundation
models~\citep{zhao2025hunyuan3d,xiang2026native,li2025triposg}
can infer detailed geometry from a single image, but typically produce
a monolithic mesh without explicit part structure.
One way to recover this structure is to apply a class-agnostic
segmenter~\citep{liu2025partfield,yang2024sampart3d,zhu2026partsam,ma2025p3}
to the generated shape. In this pipeline, the generator produces only
geometry, and a separately trained segmenter infers its decomposition
afterward (Fig.~\subfigref{fig:paradigms}{a}).
Another line of work generates the constituent parts directly from
an image, representing them with separate sets of latent
tokens~\citep{lin2026partcrafter,he2026unipart}
or producing them sequentially~\citep{chen2026autopartgen,li2026sculpt}.
These designs allocate computation to individual parts, increasing
the generation cost as the number of parts grows
(Fig.~\subfigref{fig:paradigms}{b}).

A part decomposition is defined by which voxels belong together.
Renumbering the parts leaves these relationships
unchanged~\citep{debrabandere2017semantic}.
This suggests representing part membership through a shared embedding
space, where voxels belonging to the same part have similar features.
We build on this observation to introduce \methodname.
At its core is a structured \emph{co-latent}, an extension of
TRELLIS.2's structured latent~\citep{xiang2026native} that jointly
encodes geometry and part membership.
Its decoder reconstructs geometry and predicts a part embedding at
each voxel. An intra-object contrastive
objective~\citep{khosla2020supervised} encourages embeddings from
the same part to be close and those from different parts to be
separated. Because supervision depends only on whether voxels
belong to the same part, the objective is invariant to part
indexing. Clustering the decoded embeddings then yields the
part decomposition.

We fine-tune TRELLIS.2's flow models to generate the co-latent
conditioned on a single image or a partial point cloud.
Geometry and part embeddings are thus produced together, without
allocating separate latent tokens or generation steps to each part
(Fig.~\subfigref{fig:paradigms}{c}).
Clustering the embeddings partitions the generated surface into parts while
preserving the geometry of the assembled object.
This also separates shape generation from the choice of decomposition
granularity: varying the number of clusters yields coarser or finer partitions of
the same surface. 

In summary, we make the following contributions:
\begin{itemize}
    \item A structured co-latent representation that jointly encodes
    geometry and part membership, learned with an intra-object
    contrastive objective invariant to part indexing.

    \item A framework for part-aware 3D generation from a single image
    or a partial point cloud, which jointly generates geometry and
    part embeddings and supports different decomposition
    granularities without regenerating the shape.

    \item Improved part segmentation and generation: on PhysX-Mobility
    and SimReady, our co-latent improves GT-$K$ mIoU over the best
    class-agnostic segmenter by 2.5 and 15.9 points and
    part-level F1@0.05 in single-image generation
    from 0.438 to 0.515 over the strongest baseline.
\end{itemize}

%% file: figures/paradigms.tex
\begin{figure}[t]
    \centering
    \includegraphics[width=\linewidth]{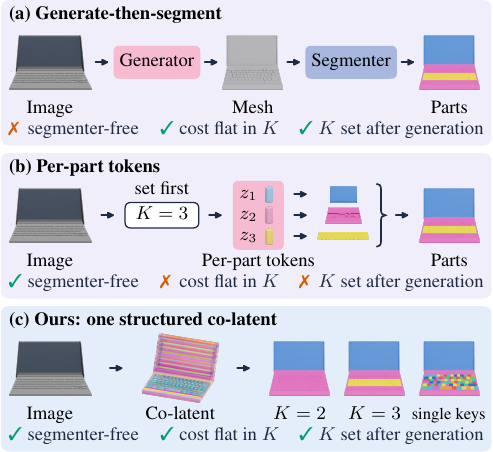}
    \caption{\textbf{Three paradigms for part generation.} (a) A separate segmenter decomposes the generated mesh. (b) Per-part-token methods allocate a latent set to each part, with the count $K$ specified before generation. (c) \methodname generates geometry and membership embeddings from one structured co-latent. Different cuts of the embedding hierarchy change the decomposition without regenerating the asset. The laptop schematic illustrates progressively finer partitions. Here,
    `cost flat in $K$' means that the end-to-end runtime for one decomposition stays roughly constant as the requested part count $K$ varies.}
    \label{fig:paradigms}
\end{figure}

%% file: sections/03_related_works.tex
\section{Related Work}

\paragraph{3D object generation.}
Native 3D generators learn a distribution over compact shape
representations.
These representations include triplanes~\citep{wu2024direct3d} and
latent vector sets~\citep{zhang20233dshape2vecset,zhao2023michelangelo},
which are decoded into implicit fields.
CLAY~\citep{zhang2024clay}, TripoSG~\citep{li2025triposg}, and
Hunyuan3D 2.1~\citep{hunyuan3d2025hunyuan3d} use vector-set latents
for detailed image-conditioned generation.
TRELLIS~\citep{xiang2025structured} and
TRELLIS.2~\citep{xiang2026native} organize latent features on sparse
voxel grids, preserving spatial correspondence between the features
and geometry.

Other image-to-3D pipelines recover geometry from synthesized
views~\citep{liu2023zero123,long2024wonder3d} or use large reconstruction
models to map observed or generated images to 3D
representations~\citep{hong2024lrm,xu2024instantmesh,tang2024lgm,chen2024lara}.
For partial point clouds, dedicated completion
networks~\citep{yu2021pointr} reconstruct missing geometry, while
multimodal generators~\citep{hunyuan3d2025omni} use the observed points
as a generation condition.
These approaches recover whole-object geometry without explicitly
representing part membership. We extend TRELLIS.2's structured latent
to encode geometry and part membership together.

\paragraph{3D part understanding.}
Part segmentation assigns structure to an observed shape.
Supervised methods predict predefined part categories on point
clouds~\citep{qi2017pointnet} or meshes~\citep{hanocka2019meshcnn}.
Open-world methods broaden this setting through transferred 2D
cues~\citep{abdelreheem2023satr,liu2023partslip} and prompt-based
selection~\citep{ma2025p3,zhu2026partsam}.

Feature-based grouping represents membership without fixing the
meaning of each part index.
Discriminative embedding losses~\citep{debrabandere2017semantic} learn
this relation for instances.
SAMPart3D~\citep{yang2024sampart3d} and
GARField~\citep{kim2024garfield} learn features for grouping shapes or
scenes at multiple granularities.
PartField~\citep{liu2025partfield} uses contrastive supervision to learn
a feedforward model that predicts part features on an input mesh and
groups them by clustering. Our method generates a shared latent from a
single image or a partial point cloud and decodes it into geometry 
and part embeddings. 

Generative priors also support part understanding and completion.
Neural Part Priors~\citep{bokhovkin2023neuralpartpriors} fits learned
object and part representations to incomplete RGB-D scans.
HoloPart~\citep{yang2026holopart} and X-Part~\citep{yan2026xpart}
recover complete part geometries from input shapes.
EI-Part~\citep{sun2026eipart} completes parts in an exploded state,
then refines their geometry in the assembled state.
SegviGen~\citep{li2026segvigen} repurposes TRELLIS.2 to predict
part-indicative colors conditioned on an asset's geometry.
In contrast, our decoder jointly predicts geometry and continuous 
part embeddings from a shared latent. 

\paragraph{Compositional 3D generation.}
Part-based representations range from segmented point
clouds~\citep{mandikal20183d} and
primitives~\citep{paschalidou2020learning} to learned implicit parts.
SPAGHETTI~\citep{hertz2022spaghetti} separates the spatial arrangement
and intrinsic geometry of implicit parts for shape editing, while
SALAD~\citep{koo2023salad} learns a cascaded diffusion model over
part-level representations.
Multi-view methods generate or reconstruct part geometry through
images~\citep{chen2025partgen,liu2024part123}.
Recent native 3D methods use a separate set of latent tokens for each part,
as in PartCrafter~\citep{lin2026partcrafter},
CoPart~\citep{dong2025copart}, and MoCA~\citep{li2025moca}, or pack components into shared
volumes~\citep{tang2026efficient,yu2026kaininja}.
Other designs guide generation with segmented
meshes~\citep{zhao2026seeing} or image
masks~\citep{yang2025omnipart,lin2026seg3dparts}, decompose assets
through exploded dynamics~\citep{zhang2025bang}, or generate parts
sequentially through addition~\citep{chen2026autopartgen} or
subtraction~\citep{li2026sculpt}.

Several methods encode part structure within an object-level latent.
UniPart~\citep{he2026unipart} jointly encodes geometry and segmentation,
then conditions a separate part-generation stage on the whole-object
and segmented latents.
PartMat~\citep{fu2026partmat} decodes a fixed set of material-component
SDF channels from a global latent, conditioned on an image and
whole-object geometry.
Concurrent work OmniLatent~\citep{yang2026omnilatent} jointly models
geometry, deformation, appearance, and binary part IDs in a shared
latent, decoding surface membership through six binary channels.
We extract parts by clustering our continuous part embeddings, so varying
the cluster count gives different granularities on the same generated
surface without another generation pass.
Articulated-object generators additionally model joints and kinematic
structure~\citep{lei2023nap,liu2024cage}.
Our method focuses on geometric part decomposition.

%% file: sections/04_method.tex
\input{figures/method}

\section{TENON}
\label{sec:method}

Given an image or a partial point cloud, \methodname generates a structured co-latent that decodes into geometry and part embeddings. We first learn the co-latent through joint geometry reconstruction and part supervision, then train conditional flows to generate it from the observation. Clustering the decoded embeddings partitions the surface, allowing the part count to be chosen after generation (\cref{fig:method-overview}).

\subsection{Geometry Representation}
\label{sec:method-overview}

We use the O-Voxel representation~\citep{xiang2026native} to store
geometry on the cells of an $R^3$ grid that intersect the surface.
Each of these $L$ \emph{active voxels} has an integer grid coordinate
$\voxelcoord_i$ and geometry features $\shapefeat_i$:
\begin{equation}
    \ovoxel=\{(\voxelcoord_i,\shapefeat_i)\}_{i=1}^{L}
    \label{eq:ovoxel}
\end{equation}
The features contain a dual vertex $\dual_i\in[0,1]^3$ in voxel-local
coordinates, edge-intersection flags, and a splitting weight.
Together, they define a mesh by connecting neighboring dual vertices
across intersected edges and triangulating the resulting quadrilaterals,
following dual
contouring~\citep{ju2002dual,chen2022neural}.
The grid spans $[-\tfrac12,\tfrac12]^3$, so the object-space position
of the dual vertex is
$\boldsymbol{x}_i=(\voxelcoord_i+\dual_i)/R-\tfrac12(1,1,1)^\top$.

A sparse convolutional VAE compresses this representation by a factor
of $16$ along each spatial axis. The structured latent
$\structlatent=\{(\boldsymbol{s}_j,\boldsymbol{z}_j)\}_{j=1}^{M}$
consists of feature vectors $\boldsymbol{z}_j$ on $M$ occupied cells
of the coarse grid. Their coordinates form the sparse support
$\sparsestruct=\{\boldsymbol{s}_j\}_{j=1}^{M}$.
The decoder reconstructs the fine-grid support and geometry, yielding
$\widehat{\ovoxel}$.

\subsection{Structured Co-Latent}
\label{sec:part-aware-vae}
We represent part membership through continuous
embeddings, trained to be similar within each part and distinct across
parts. The decoder thus predicts part structure at each voxel alongside
geometry, with an output size that does not depend on the number of parts.

We augment the shape decoder with a part head that outputs an embedding $\partfeat_i\in\mathbb{R}^{d_p}$ at each active voxel. The head is a lightweight MLP whose
input combines the shared decoder features with a Fourier encoding of
the voxel coordinate~\citep{tancik2020fourier}.
At inference, the augmented decoder produces
\begin{equation}
    \mathcal{D}(\structlatent)=
    \{(\widehat{\voxelcoord}_i,
       \widehat{\ovoxel}^{\mathrm{shape}}_i,\partfeat_i)\}_{i=1}^{\widehat{L}}
    \label{eq:colatent}
\end{equation}
where hats distinguish decoded geometry and support from the input
representation, and $\widehat{L}$ is the number of decoded voxels.
Geometry and part embeddings are decoded from the same latent. Training the encoder
with the part objective makes this latent encode part membership as
well as geometry, while its grid layout and feature dimension remain
those of the shape latent. We call the result a structured
\emph{co-latent}.

\paragraph{Training.}
Each active voxel $i$ of a training mesh takes the part label
$\partlabel_i$ of the annotated triangle nearest to its object-space
dual vertex $\boldsymbol{x}_i$.
During training, decoder upsampling follows the ground-truth subdivision
structure through teacher forcing, so the output voxels correspond
one-to-one with the labeled training voxels.
Part supervision therefore requires no spatial matching of predictions
to labels.

We jointly optimize the encoder, geometry decoder, and part head with
\begin{equation}
    \mathcal{L}_{\mathrm{VAE}}
    =\mathcal{L}_{\mathrm{shape}}
    +\lambda_{\mathrm{part}}\mathcal{L}_{\mathrm{con}}
    \label{eq:vae-objective}
\end{equation}
Here, $\mathcal{L}_{\mathrm{shape}}$ is the pretrained shape VAE's
objective, comprising geometry reconstruction, sparse-support
prediction, rendering supervision, and KL regularization.
The second term supervises part membership through
intra-object supervised contrastive learning~\citep{khosla2020supervised}.

For each object, we sample a set of voxel indices $\mathcal{I}$ without
replacement, weighting each voxel by the inverse size of its part.
This reduces the dominance of large parts~\citep{kang2020decoupling}.
For each anchor $i$, the positive set contains the other sampled voxels with the
same label,
$\mathcal{P}(i)=\{k\in\mathcal{I}\setminus\{i\}:\partlabel_k=\partlabel_i\}$.
For anchors with at least one positive, the loss is
\begin{equation}
\ell_i=-\frac{1}{|\mathcal{P}(i)|}
\sum_{k\in\mathcal{P}(i)}
\log\frac{\exp(\widetilde{\partfeat}_i^\top
                   \widetilde{\partfeat}_k/\tau)}
{\sum_{a\in\mathcal{I}\setminus\{i\}}
 \exp(\widetilde{\partfeat}_i^\top\widetilde{\partfeat}_a/\tau)}
\label{eq:part-vae-objective}
\end{equation}
Here, $\widetilde{\partfeat}_i$ is the L2-normalized embedding,
$\tau>0$ is the temperature, and the denominator includes all
sampled voxels except the anchor. We average $\ell_i$ over anchors with
at least one positive within each object, then average over objects to
obtain $\mathcal{L}_{\mathrm{con}}$.
The positive sets and sampling weights are unchanged by
renumbering the parts, so supervision depends on membership rather
than the numerical labels. Both objectives update the shared decoder
and encoder, encouraging the co-latent to retain geometry and part
information.

\subsection{Conditional Generation}
\label{sec:part-aware-flow}

We learn the conditional distribution of the co-latent in two stages.
A sparse-structure flow samples a latent that is decoded into the
support $\sparsestruct$, and a shape flow then generates the co-latent
features on that support. 
The updated shape encoder supplies the shape-flow targets. We train both stages
using flow matching~\citep{lipman2023flow}.
Since the decoder recovers geometry and part embeddings from a single co-latent,
a separate per-part generation stage is not needed.

We train separate models for image and partial-point-cloud conditions.
In both, observation features enter the diffusion transformers (DiTs) through cross-attention.
For images, a frozen DINOv3 encoder~\citep{simeoni2025dinov3} supplies
patch tokens.
For point clouds, the input consists of 3D points sampled from the surface
visible from a single viewpoint, expressed in the canonical object frame. 
A frozen Utonia encoder~\citep{zhang2026utonia} extracts features, which
a learned linear layer projects to the DiT condition width.
To provide explicit spatial coordinates, the sparse-structure stage
also adds a Fourier encoding of each condition token's position.
We train the conditioning layers jointly with the flows while keeping
the feature encoders frozen.

\subsection{Part Extraction}
\label{sec:inference}

After decoding, Ward agglomeration~\citep{ward1963hierarchical} builds a tree 
over the L2-normalized voxel embeddings, with merges constrained by a
spatial adjacency graph. Cutting the tree at $K$ clusters
assigns each voxel a part label, so the same shape and embeddings can be reused across cuts.
Each generated-mesh face takes the majority label of the three dual vertices nearest to its centroid, with ties resolved by the nearest vertex. For generated meshes, we apply fragment cleanup after assigning face labels. For segmentation
on benchmark meshes, we transfer voxel embeddings to the faces before clustering.

%% file: figures/method.tex
\begin{figure*}[t]
    \centering
    \includegraphics[width=\textwidth]{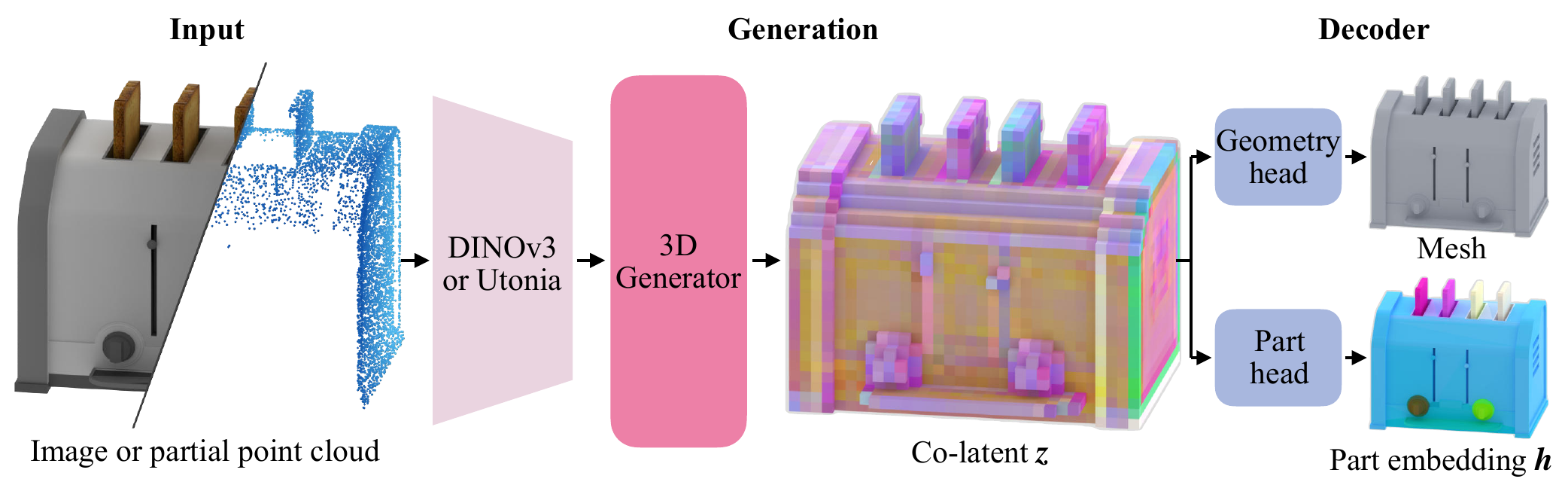}
    \preprintcaptionspacing
    \caption{\textbf{Overview of \methodname.} Image features from DINOv3 or point-cloud features from Utonia condition the generation of a structured co-latent $\structlatent$. A shared decoder reconstructs geometry and predicts a membership embedding $\partfeat_i$ at each active voxel. Clustering the embeddings extracts explicit parts, with the part count chosen after generation.}
    \label{fig:method-overview}
\end{figure*}

%% file: sections/05_experiments.tex
\section{Experiments}

We first evaluate how well the co-latent supports part segmentation
on existing shapes (\cref{sec:seg-comparison}).
For single-image generation, we evaluate whole-object and part geometry and measure the cost
of requesting multiple decompositions of the same asset (\cref{sec:image_gen}). We then examine 
generation from a partial point cloud (\cref{sec:point_cloud_gen}) and ablate VAE fine-tuning and
voxel sampling (\cref{sec:ablation}).

\subsection{Experimental Setup}
\paragraph{Evaluation datasets.}
We focus on decompositions into physically separate components.
PhysX-Mobility~\citep{cao2026physx} covers everyday objects with doors,
lids, and buttons, while
PhysicalAI-SimReady-Warehouse-01~\citep{nvidia2025simready}, abbreviated
as SimReady, contains assemblies such as stacked pallets and loaded
racks. Their parts correspond to components within an object and
individual objects within an assembly, respectively.
Segmentation is evaluated on 524 assets: 438 from PhysX-Mobility and
86 from SimReady. For single-image generation, we retain assets with
at most 16 ground-truth parts, the limit of the released PartCrafter
implementation. After excluding overlaps with the flow training data,
all generation methods are evaluated on the same 406 assets.

\paragraph{Training data.}
Only the VAE requires part annotations. Once trained, it can encode unlabeled shapes
into co-latents for flow training.
The VAE training set combines Artiverse~\citep{iliash2026artiverse},
Articraft~\citep{zhou2026articraft}, HY3D-Bench~\citep{hunyuan3d2026hy3d},
PartNet-Mobility~\citep{xiang2020sapien}, GRScenes~\citep{wang2024grutopia},
ArtVIP~\citep{jin2026artvip}, PartVerse-XL~\citep{ding2026fullpart},
PartNeXt~\citep{wang2026partnext}, and
WorldSimReady-Home~\citep{world_simready_home}.
Labels follow each dataset's part structure: articulation links for
articulated datasets, human-annotated parts for PartVerse-XL and
PartNeXt, and connected components for HY3D-Bench.
We retain assets with 2--128 parts, at most 1.5M active voxels, and at
most 8M faces, yielding 248{,}588 assets with over 3 million parts.
For flow training, we remove these restrictions and further include 3DCoMPaT++~\citep{slim_3dcompatplus_2023}
and 19,244 in-house indoor assets, yielding 289,400 training assets after removing 
duplicates and benchmark assets. The shape flow is trained only on co-latents with at most $M=8{,}192$ occupied cells.

\vspace{-0.5em}
\paragraph{Implementation.}
We initialize the shape VAE and image-conditioned flows from
TRELLIS.2~\citep{xiang2026native} and retain its flow architectures and training conventions.
We fine-tune the encoder and geometry decoder jointly with the new part head for
100K steps at resolution $512^3$. The part head is a two-layer MLP with width 512 and
512-dimensional output, and its Fourier encoding uses 10 frequency
bands. We set $\lambda_{\mathrm{part}}=0.5$ and $\tau=0.1$. For each object,
we sample up to 1{,}024 active voxels for the contrastive loss. 
The image-conditioned sparse-structure and shape flows are fine-tuned for 200K and 250K steps, respectively.
The point-cloud flows are initialized from their corresponding image-conditioned checkpoints
and trained for 40K steps. Total training takes approximately 2{,}500 GPU-hours, mostly on H100s.
Textured outputs use the released TRELLIS.2 texturing pipeline. 
Additional implementation details, including batch sizes and learning rates for each training stage, are provided in the supplementary material. 

\subsection{Class-agnostic Part Segmentation}
\label{sec:seg-comparison}
\input{figures/seg_fan_safe}
\input{tables/part_segmentation}

\paragraph{Protocol.}
We compare with PartField~\citep{liu2025partfield},
PartSAM~\citep{zhu2026partsam}, and P$^3$-SAM~\citep{ma2025p3}.
All methods use their own features on the same benchmark mesh with
face-adjacency-constrained Ward clustering~\citep{ward1963hierarchical}.
Our decoder produces features at active voxels. To apply the same
mesh-based evaluation, we transfer features from the three nearest
voxels to each benchmark face and cluster the resulting face features.
We evaluate these partitions directly, without fragment cleanup.

We evaluate segmentation with the part count either fixed to ground
truth or chosen to obtain the best decomposition.
\emph{GT-$K$} measures the former, computing mIoU after one-to-one
Hungarian matching. \emph{Best-$K$} measures the latter: following
PartField~\citep{liu2025partfield}, we match each ground-truth part to
its highest-IoU prediction and retain the highest mIoU over
$K=2,\ldots,19$ on PhysX-Mobility and $K=2,\ldots,120$ on SimReady
for each object. For both metrics, we average IoU over ground-truth parts, then over
objects within each category, and finally over categories.

\paragraph{Results.}
\methodname achieves the highest mIoU on both benchmarks under both
protocols (\cref{tab:miou-segmentation-benchmarks}).
The largest improvement occurs on SimReady at GT-$K$: 52.5\% mIoU,
compared with 36.7\% for PartSAM, the strongest baseline.
Gains are larger on objects with ten or more parts on both benchmarks
(see the supplementary material), indicating better
separation of components in complex assemblies.

The examples in \cref{fig:seg-fan-safe} show how these errors arise 
at the ground-truth part count. PartField merges the fan blades with
the wire guard, whereas \methodname separates them. On the safe,
PartField groups the keypad buttons together while splitting the body
into several pieces. These errors combine missed component boundaries
with unnecessary splits elsewhere. Additional comparisons with all three baselines
appear in the supplementary material.

\subsection{Generation from a Single Image}
\label{sec:image_gen}

\input{tables/image_to_3d.tex}
\input{figures/application.tex}

\paragraph{Protocol.}
We compare with a generation-then-segmentation pipeline,
TRELLIS.2~\citep{xiang2026native} at resolution 512 followed by
PartField~\citep{liu2025partfield}, and three direct part generators:
PartCrafter~\citep{lin2026partcrafter},
PartPacker~\citep{tang2026efficient}, and
OmniPart~\citep{yang2025omnipart}, using their released settings.
The pipeline uses the clustering protocol in \cref{sec:seg-comparison}.

All methods receive the same rendered view. \methodname,
TRELLIS.2 + PartField, and PartCrafter additionally receive the
ground-truth part count $K_{\mathrm{GT}}$, while OmniPart and PartPacker
produce their own counts through mask-conditioned generation and
connected-component extraction, respectively.
Our parts are extracted with the clustering and cleanup procedure in
\cref{sec:inference}.

We evaluate whole-object and part geometry using Chamfer distance
(CD) and F1 at thresholds 0.1 and 0.05. Part-level evaluation first
establishes correspondences by Hungarian matching on pairwise CD.
Part CD is averaged over matched pairs. To also penalize missing and
extra components, part F1 divides the sum of matched scores by
$\max(K_{\mathrm{pred}},K_{\mathrm{GT}})$, assigning zero contribution
to unmatched parts.

\vspace{-1.0em}
\paragraph{Quantitative results.}
The gains in part recovery are accompanied by improved whole-object
geometry (\cref{tab:generation-full-and-part-geometry}).
\methodname achieves the lowest CD and highest F1 at both levels.
Relative to TRELLIS.2 + PartField, whole-object CD decreases from
0.0508 to 0.0463, while part CD decreases from 0.2789 to 0.2363.
Part F1@0.05 reaches 0.515, compared with 0.253 for OmniPart, the
strongest direct part-generation baseline on this metric.
Since OmniPart and PartPacker determine their own counts, this F1
comparison also reflects missing and extra parts. To assess part
geometry without penalizing baselines for missing or extra parts, 
we also report F1 scores over matched pairs in the supplementary material. 
\methodname still ranks first.

\paragraph{Qualitative results.}
The examples in \cref{fig:gen-qualitative} distinguish inconsistent
part assignments from missing or distorted geometry.
In the cleaning-supply cluster (row~1), each bin is one ground-truth
part, but TRELLIS.2 + PartField splits the left bin into lid and body
while leaving the adjacent bin intact. It also divides the base of
the single-door cabinet into separate panels (row~4).
These examples show that segmenting a generated surface can produce
inconsistent decompositions even for similar components.

Direct part generators exhibit geometric errors: OmniPart adds a
ground plate beneath the forklift (row~2) and flattens the three-drawer
cabinet (row~5); PartCrafter fragments the globe (row~3) and fails to
reconstruct the cleaning-supply cluster.
Occluded structure is also difficult to recover. TRELLIS.2 + PartField
and PartPacker omit the drawers behind the cabinet door (row~4),
whereas our result includes the open body and internal drawers.
The baselines also make errors in part count and grouping: OmniPart returns two
parts for the sixteen-item cleaning-supply cluster, and PartPacker
merges the three drawers while separating their handles (row~5).

\vspace{-0.5em}
\paragraph{Efficiency comparison.}
\label{sec:efficiency}
\input{figures/cumulative_cost}
We compare \methodname{}, PartCrafter, and OmniPart on 20 randomly sampled
test assets. For each asset, we use a single input image and measure cumulative
runtime over eight successive requests for 3D part decompositions at $K=2,4,\ldots,16$.
To request $K$ parts from OmniPart, we replace its SAM~\citep{kirillov2023segment} masks
with $K$ regions obtained by clustering foreground pixels by their 2D coordinates using $k$-means.
Although \methodname is slowest on the first request, it has the lowest median 
cumulative runtime by the third request ($K=6$; \cref{fig:cumulative-cost}).
After all eight requests, the median cumulative runtime per asset is 97\,s for \methodname{},
432\,s for OmniPart, and 785\,s for PartCrafter.
Because \methodname{} clusters voxel embeddings after generation, it reuses the
generated geometry, embeddings, and Ward hierarchy across requests. PartCrafter
and OmniPart need to regenerate the parts for each requested $K$, demonstrating the
runtime advantage of our method over direct part generators.
The full timing protocol is in the supplementary material.

\subsection{Generation from a Partial Point Cloud}
\label{sec:point_cloud_gen}

Real-to-sim applications require assets that faithfully reproduce the
geometry of real objects. Point clouds acquired through multi-view
stereo or 3D scanning provide geometric observations for this purpose,
but occlusions leave surfaces incomplete, and the observations alone
do not specify part structure. This motivates generating complete,
decomposable assets from partial point clouds.
Since the part generators evaluated in \cref{tab:generation-full-and-part-geometry} are image-conditioned and do not directly accept partial point clouds, we omit quantitative baseline comparisons in this setting
and evaluate the generated assets qualitatively and through simulated
interaction.

We rasterize each test mesh from a single viewpoint and record the visible
3D surface position at each foreground pixel. We randomly sample 8{,}192
of these positions to form the input point cloud. The four generated
assets are shown in \cref{fig:partial-pc-to-parts} (top).
To examine whether their decompositions support interaction with
individual components, we instantiate the part meshes as rigid bodies
in MuJoCo~\citep{todorov2012mujoco}, with convex collision hulls and hinge, slide, or free joints
specified during simulation setup. 
\cref{fig:partial-pc-to-parts} (bottom) shows these components responding
to manipulation in seven tasks: lifting the toilet lid, lifting and
setting aside the pot lid, opening two cabinet doors, pulling out a
drawer, and opening two storage-cabinet doors. The robot follows scripted motions.
The object joints are passive so the parts move in response to contact 
or suction from the robot. 
\subsection{Ablation}
\label{sec:ablation}
\input{tables/ablation.tex}
We ablate two design choices in \cref{tab:frozen-ablation}. In the first
variant, we freeze the VAE and train only the part head, retaining part-balanced
voxel sampling. In the second, we jointly fine-tune the VAE and part head but
sample voxels uniformly when computing the contrastive loss.

Jointly fine-tuning the VAE and part head improves mIoU over training the head
alone in all four settings, with GT-$K$ gains of
5.1 percentage points on PhysX-Mobility and 13.7 on SimReady.
While uniform sampling leads by 0.6 points at GT-$K$ on PhysX-Mobility,
part-balanced sampling yields higher mIoU in the other three settings,
with the largest gain at Best-$K$ on SimReady (4.0 points).
These results suggest that adapting the VAE's geometry features to part
membership improves segmentation across both benchmarks. Part-balanced sampling
gives voxels from smaller parts greater weight and improves mIoU over uniform
sampling in three of the four settings, with the largest gain on SimReady.

%% file: figures/seg_fan_safe.tex
% !TeX root = ../main.tex
\begin{figure}[t]
    \centering
    \begin{minipage}{\columnwidth}
        \setlength{\tabcolsep}{0pt}
        \begin{tabularx}{\linewidth}{@{}*{3}{>{\centering\arraybackslash}X}@{}}
            Ground truth & Ours & PartField~\cite{liu2025partfield}
        \end{tabularx}\par\nointerlineskip
        % Crop the original column labels above the fan and safe panels.
        \includegraphics[width=\linewidth,trim=0 0 0 13bp,clip]{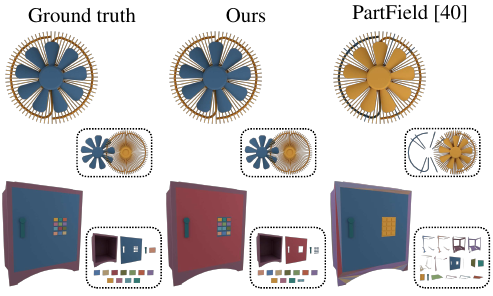}
    \end{minipage}
    \caption{\textbf{Part segmentation on PhysX-Mobility.}
    Both methods use the ground-truth part count. Insets show exploded views.}
    \label{fig:seg-fan-safe}
\end{figure}

%% file: tables/part_segmentation.tex
% !TeX root = ../main.tex
% The qualitative comparison is in figures/seg_qualitative.tex in the supplement.
\begin{table}[t]
    \centering
    \small
    \setlength{\tabcolsep}{4pt}
    \caption{\textbf{Class-agnostic part segmentation.} Face-based mIoU (\%) on 438 PhysX-Mobility and 86 SimReady assets. GT-$K$ uses the ground-truth count and one-to-one Hungarian matching; Best-$K$ selects the highest-scoring count per object, matching each ground-truth part to its best prediction. Scores are averaged over parts, objects within each category, and categories. Bold and underlining mark the best and second-best results.}
    \label{tab:miou-segmentation-benchmarks}
    \begin{tabularx}{\columnwidth}{@{}X*{4}{c}@{}}
        \toprule
        & \multicolumn{2}{c}{PhysX-Mobility} & \multicolumn{2}{c}{SimReady} \\
        \cmidrule(lr){2-3}\cmidrule(lr){4-5}
        Method & Best-$K$ $\uparrow$ & GT-$K$ $\uparrow$
        & Best-$K$ $\uparrow$ & GT-$K$ $\uparrow$ \\
        \midrule
        PartField~\cite{liu2025partfield} & 74.44 & \underline{62.93} & 52.31 & 35.42 \\
        PartSAM~\cite{zhu2026partsam} & \underline{74.53} & 61.26 & \underline{54.29} & \underline{36.65} \\
        P$^3$-SAM~\cite{ma2025p3} & 70.41 & 57.81 & 47.00 & 29.88 \\
        Ours      & \textbf{77.17} & \textbf{65.48} & \textbf{67.70} & \textbf{52.53} \\
        \bottomrule
    \end{tabularx}
\end{table}

%% file: tables/image_to_3d.tex
% !TeX root = ../main.tex
\begin{figure*}[!t]
    \centering
    % Typeset the header here so each citation links to the paper's bibliography.
    \begin{minipage}{\textwidth}
        \setlength{\tabcolsep}{0pt}
        \begin{tabularx}{\linewidth}{@{}*{7}{>{\centering\arraybackslash}X}@{}}
            Input image & Ground truth & Ours &
            TR+PF~\cite{xiang2026native,liu2025partfield} &
            OmniPart~\cite{yang2025omnipart} &
            PartPacker~\cite{tang2026efficient} &
            PartCrafter~\cite{lin2026partcrafter}
        \end{tabularx}\par\nointerlineskip
        \includegraphics[width=\linewidth,trim=0 0 0 28bp,clip]{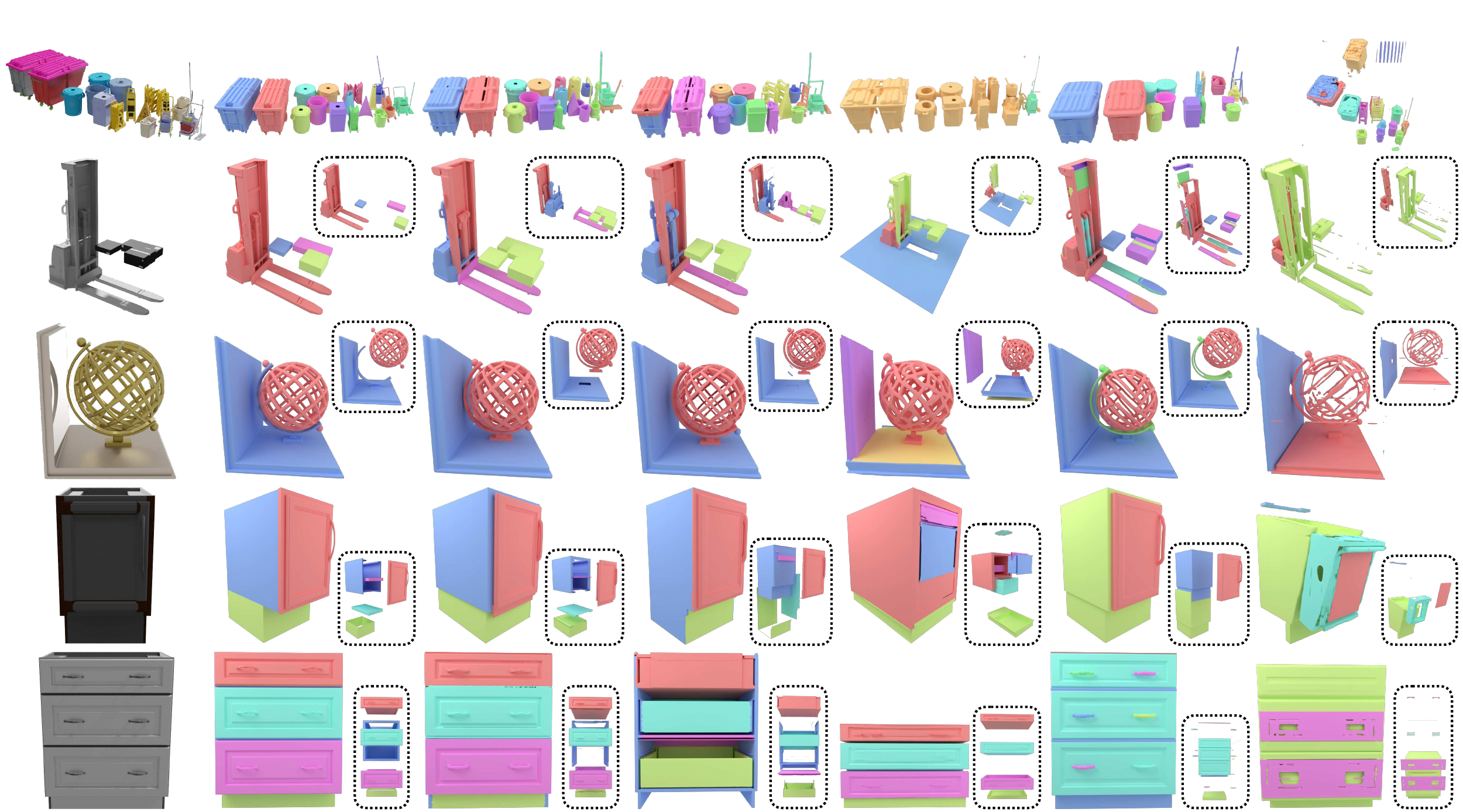}
        \refstepcounter{figure}\label{fig:gen-qualitative}%
        \refstepcounter{table}\label{tab:generation-full-and-part-geometry}%
        \preprintcaptionspacing
        \caption*{\textbf{Single-image part generation.} Top (\generationpanelref{fig:gen-qualitative}): qualitative comparisons from the same conditioning images, with dashed insets showing exploded views. TR+PF denotes TRELLIS.2 + PartField. Bottom (\generationpanelref{tab:generation-full-and-part-geometry}): whole-object and part-level geometry on 406 test assets. Parts are matched by Hungarian assignment on CD. Part CD averages matched pairs; part F1 additionally penalizes unmatched parts. Bold and underlining indicate the best and second-best scores, respectively.}
    \end{minipage}
    \vspace{0.8em}

    \begin{minipage}{\textwidth}
        \centering
        \setlength{\tabcolsep}{5pt}
        \begin{tabularx}{\textwidth}{@{}l*{6}{>{\centering\arraybackslash}X}@{}}
            \toprule
            & \multicolumn{3}{c}{Full-object geometry}
            & \multicolumn{3}{c}{Part-level geometry} \\
            \cmidrule(lr){2-4}\cmidrule(lr){5-7}
            Method & CD $\downarrow$ & F1@0.1 $\uparrow$ & F1@0.05 $\uparrow$
            & CD $\downarrow$ & F1@0.1 $\uparrow$ & F1@0.05 $\uparrow$ \\
            \midrule
            PartCrafter~\cite{lin2026partcrafter}
                & 0.1110
                & 0.8103
                & 0.5812
                & 0.3607
                & 0.3579
                & 0.2061 \\
            PartPacker~\cite{tang2026efficient}
                & 0.0693
                & 0.9206
                & 0.7659
                & 0.2608
                & 0.2854
                & 0.2042 \\
            OmniPart~\cite{yang2025omnipart}
                & 0.0839
                & 0.8866
                & 0.7185
                & \underline{0.2420}
                & 0.3658
                & 0.2533 \\
            TRELLIS.2~\cite{xiang2026native} + PartField~\cite{liu2025partfield}
                & \underline{0.0508}
                & \underline{0.9534}
                & \underline{0.8653}
                & 0.2789
                & \underline{0.5636}
                & \underline{0.4379} \\
            Ours
                & \textbf{0.0463}
                & \textbf{0.9654}
                & \textbf{0.8850}
                & \textbf{0.2363}
                & \textbf{0.6327}
                & \textbf{0.5150} \\
            \bottomrule
        \end{tabularx}
    \end{minipage}
\end{figure*}

%% file: figures/application.tex
% !TeX root = ../main.tex
\begin{figure*}[t]
    \centering
    \includegraphics[width=\textwidth]{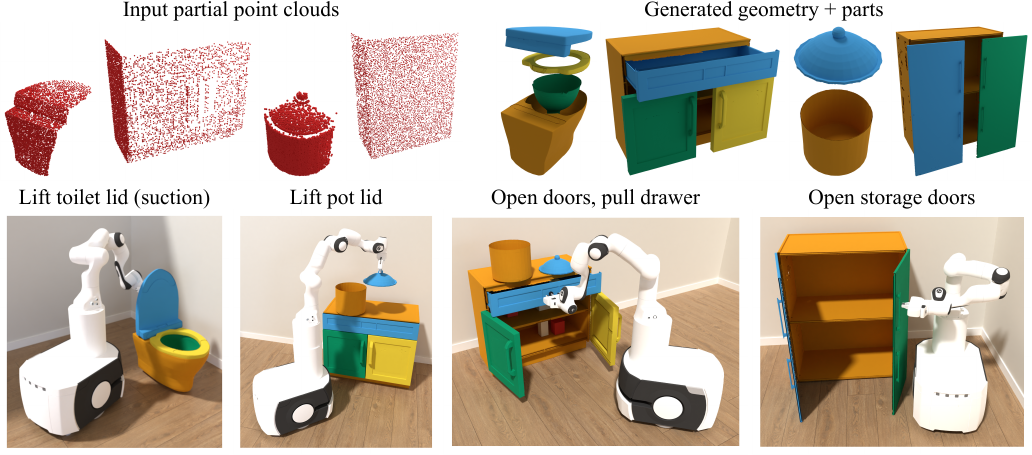}
    \vspace{-1.6em}
    \caption{\textbf{Generated parts in simulated interaction.} Top: partial point clouds of four objects and exploded views of the generated assets. Bottom: a mobile manipulator lifts lids, opens doors, and pulls out a drawer in MuJoCo. Joints and convex collision hulls are supplied during simulation setup. The robot follows scripted motions, and contact or suction from the robot moves the parts at their passive joints.}
    \label{fig:partial-pc-to-parts}
\end{figure*}

%% file: figures/cumulative_cost.tex
% !TeX root = ../main.tex
\begin{figure}[t]
    \centering
    \includegraphics[width=\linewidth]{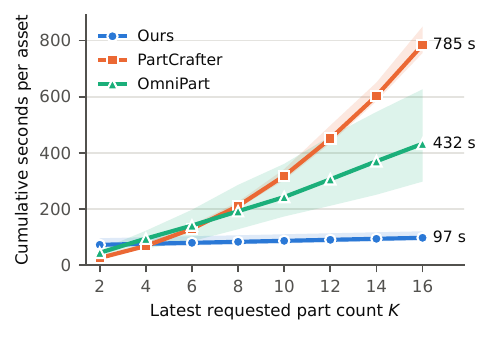}
    \vspace{-1.6em}
    \caption{\textbf{Cumulative runtime across decomposition granularities.} We request $K=2,4,\ldots,16$ successively for 20 randomly sampled images, using one RTX 4090 per run. Curves show the median across assets; bands show the interquartile range.}
    \label{fig:cumulative-cost}
\end{figure}

%% file: tables/ablation.tex
\begin{table}[t]
    \centering
    \small
    \setlength{\tabcolsep}{4pt}
    \caption{\textbf{Effect of VAE fine-tuning and voxel sampling.}
    We report test mIoU (\%) after 10K steps.}
    \label{tab:frozen-ablation}
    \begin{tabularx}{\columnwidth}{@{}X*{4}{c}@{}}
        \toprule
        & \multicolumn{2}{c}{PhysX-Mobility} & \multicolumn{2}{c}{SimReady} \\
        \cmidrule(lr){2-3}\cmidrule(lr){4-5}
        Variants & Best-$K$ $\uparrow$ & GT-$K$ $\uparrow$
        & Best-$K$ $\uparrow$ & GT-$K$ $\uparrow$ \\
        \midrule
        Frozen VAE & 69.83 & 57.40 & 50.15 & 32.66 \\
        Uniform sampling & 74.98 & \textbf{63.10} & 60.08 & 44.97 \\
        \midrule
        Ours       & \textbf{76.02} & 62.48 & \textbf{64.12} & \textbf{46.39} \\
        \bottomrule
    \end{tabularx}
\end{table}

%% file: sections/06_discussion.tex
\section{Conclusion}
We presented \methodname, which generates compositional 3D assets from
a single image or a partial point cloud. Its structured co-latent decodes
into geometry and part embeddings. Clustering these embeddings at different
granularities yields coarser or finer partitions of the same generated
surface. On PhysX-Mobility and SimReady, \methodname improves part
segmentation and single-image generation, with larger segmentation gains
on objects with ten or more parts. We further showed how our generated mesh
can be deployed in a simulation environment for robotic manipulation.  

\vspace{-0.5em}
\paragraph{Limitations.}
Although our method produces compelling part decompositions, there are several limitations.
First, each active voxel carries only one part embedding, which limits the model's ability
to distinguish surfaces from different parts within the same cell. Our simulations also require
separately specified joints. Learning to predict how the generated parts connect and move would extend
\methodname from geometric part decomposition to articulated object generation.
An exciting avenue for future work is to use agentic data pipelines~\citep{zhou2026articraft} to
build a dataset with joint annotations at multiple levels of part decomposition.
Overall, we hope this work inspires future methods that capture how 3D objects are assembled and how their parts move during interaction.

%% file: sections/07_supplementary.tex
\clearpage
\renewcommand{\thepage}{S\arabic{page}}
\setcounter{page}{1}
\maketitlesupplementary
\appendix
\renewcommand{\thesection}{S\arabic{section}}
\renewcommand{\thefigure}{S\arabic{figure}}
\renewcommand{\thetable}{S\arabic{table}}
\renewcommand{\theequation}{S\arabic{equation}}
\renewcommand{\theHsection}{S\arabic{section}}
\renewcommand{\theHfigure}{S\arabic{figure}}
\renewcommand{\theHtable}{S\arabic{table}}
\renewcommand{\theHequation}{S\arabic{equation}}
\setcounter{figure}{0}
\setcounter{table}{0}
\setcounter{equation}{0}

We present supplemental implementation details and results here. 
\textbf{Additional qualitative results, recorded 3D comparisons, and simulation
videos are available on the supplementary website}.

\section{Ablations}
\label{supp:ablations}

\paragraph{Voxel vs.\ face clustering.}
\input{tables/readout_ablation.tex}
\cref{tab:readout} clusters the same generations of TRELLIS.2 +
PartField and of \methodname in three ways. For TRELLIS.2 + PartField, voxel
clustering queries PartField's features at the dual vertices of TRELLIS.2's
decoded voxels; the clustering, face labeling, and fragment removal are
otherwise identical to ours (\cref{supp:impl}). Voxel clustering
improves over face clustering for our embeddings but not for PartField's
features, so \cref{tab:generation-full-and-part-geometry} keeps face
clustering for TRELLIS.2 + PartField. \methodname outperforms TRELLIS.2 +
PartField in all three settings, and fragment removal changes the scores little
for either method.

\section{Implementation Details}
\label{supp:impl}

\paragraph{Part head.}
The part head reads the 64-channel, layer-normalized features from which the
output layer of the decoder predicts the O-Voxel attributes $\shapefeat_i$ of
each active voxel. It concatenates them with a Fourier
encoding~\citep{tancik2020fourier} of the voxel coordinate
$\boldsymbol{u}_i=\voxelcoord_i/R-\tfrac12(1,1,1)^\top\in[-\tfrac{1}{2},\tfrac{1}{2})^3$,
consisting of $\sin(2^b\pi\boldsymbol{u}_i)$ and $\cos(2^b\pi\boldsymbol{u}_i)$ for
$b=0,\ldots,9$, or 60 values. A linear layer of width 512, a GELU, and a
second linear layer map the resulting 124 values to the embedding
$\partfeat_i\in\mathbb{R}^{d_p}$ with $d_p=512$. The head adds 0.33M
parameters to the 829M of the VAE; the encoder and decoder are otherwise
unchanged.

\paragraph{Contrastive objective.}
\input{figures/training_algo}
\cref{fig:training-objective} illustrates the contrastive term of
\cref{eq:vae-objective}. From each object, we draw $|\mathcal{I}|=\min(1024,L)$
of its $L$ active voxels without replacement, with probability proportional to
$1/n_{\partlabel_i}$, where $n_y$ is the number of active voxels with part
label $y$. Each part thus has the same initial sampling weight. We compute cosine
similarities between embeddings and divide them by $\tau=0.1$, with $\lambda_{\mathrm{part}}=0.5$ in the overall objective. Objects
with a single part provide no supervision and are skipped, as are sampled
voxels without a positive. We average the anchor losses within each object,
then over the objects in the batch.

\paragraph{Training hyperparameters.}
\input{tables/training_hyperparameters}
\cref{tab:hyperparameters} lists the settings that differ across the
six training stages. All stages use AdamW~\citep{loshchilov2017decoupled}
with a constant learning rate and no warm-up, keep an exponential moving
average of the weights with decay 0.9999, and use TRELLIS.2's adaptive
gradient clipping. We evaluate EMA weights except in
\cref{tab:frozen-ablation}, where all variants use raw weights at 10K steps.
The VAE trains in
fp16 mixed precision, with AdamW's default $\beta=(0.9,0.999)$ and no weight
decay. It keeps TRELLIS.2's loss weights but computes the rendering losses at
$512\times512$ instead of $1024\times1024$. The flows train in bf16 mixed
precision, with $\beta=(0.9,0.95)$ and a weight decay of 0.01, and drop the
condition with probability 0.1 for classifier-free guidance. For the sparse-structure flows, we sample timesteps from a logit-normal distribution
whose underlying normal distribution has mean 1 and standard deviation 1.
For the shape flows, we sample timesteps uniformly. Both the second
image sparse-structure stage and the point-cloud sparse-structure stage drop
the in-house indoor assets and initially weight each dataset in proportion to
the square root of its size.
Within HY3D-Bench, selected indoor assets receive three times the sampling
weight of other assets. We cap each asset's expected number of draws over
a 50K-step schedule at 40 and redistribute the excess probability to uncapped
assets.
For the point-cloud flows, Utonia stays frozen. Both flows learn a feature projection
from scratch, and the sparse-structure flow also learns a positional MLP.

\paragraph{Sampling.}
All geometry flows, image- and point-cloud-conditioned, use the default sampler
settings of TRELLIS.2, with 12 steps and a classifier-free guidance strength of
7.5.

\paragraph{Voxel clustering.}
For generated meshes, we build the clustering graph of \cref{sec:inference} by
binning the decoded dual vertices into cells of width $1/512$ in object space
and using a 26-neighborhood lookup on these cells. If the graph has several
connected components, we link the first vertex of each component to the first
vertex of the next, in the order the components are found, as in PartField's
implementation~\citep{liu2025partfield}. The graph is then connected, so its
Ward hierarchy can be cut at any $K$. Each face takes the majority label of the
three dual vertices nearest to its centroid; if all three labels differ, it
takes the label of the nearest one.

\paragraph{Fragment removal.}
For each mesh vertex, we link its first incident face to the other faces
sharing that vertex. In each round, each part keeps its largest connected
piece on this graph, measured by face count. Each remaining piece takes
the label of the neighboring part with which it shares the most graph
edges. A piece with no neighbor of another label keeps its label.
We apply the updates simultaneously and stop after 20 rounds or when no
labels change. Since each part retains at least one piece, cleanup
preserves the number of parts present on the surface. We clean each cut
independently, so decompositions at different $K$ need not be nested.

\paragraph{Laptop illustrations.}
For the laptop illustrations in \cref{fig:teaser,fig:paradigms}, we combine
fine keyboard clusters with coarse lid/base labels using geometric criteria,
apply size-aware fragment cleanup, and remove two isolated mesh fragments.

\paragraph{Textures.}
We texture our meshes with the released texturing pipeline of
TRELLIS.2~\citep{xiang2026native}, without changes. It voxelizes the mesh into
an O-Voxel grid at $1024^3$ and encodes it with the original TRELLIS.2 shape
encoder. Its texture flow then generates PBR attributes on the active voxels,
conditioned on the input image and on this shape latent, and the attributes are
baked into a $4096\times4096$ texture atlas. The texture flow thus receives the
latent that the original encoder assigns to our mesh rather than our co-latent,
and needs no retraining. Baking keeps the faces of our mesh, so each textured
face takes the part label of the face with the same centroid.

\paragraph{Point-cloud conditioning.}
We rasterize each training mesh from its eight conditioning cameras at
$512\times512$, doubling the resolution until the object covers at least
8{,}192 pixels, and keep the first visible surface point of
8{,}192 randomly chosen object pixels per view. For HY3D-Bench, whose
conditioning images are rendered by its authors, we draw the eight cameras from
the camera distribution of TRELLIS.2 instead. In both training and evaluation,
we express the points in the complete mesh's canonical frame, without
recentering or rescaling each partial view. Each
training step uses one random view, subsampled on a grid of cell size 0.01 to
one random point per occupied cell. Utonia receives only the point
coordinates, with its color and normal channels set to zero. We concatenate
the features of its last three stages at the resolution of the third, giving
1{,}224 channels per token, and project them to the condition width of 1{,}024
with a layer normalization and a linear layer of 1.26M parameters.
To provide position information in the object frame, the sparse-structure
flow encodes each token coordinate using 8 Fourier frequency bands, passes
the encoding through a two-layer MLP, and adds the result to the token features.
The MLP has 1.10M parameters and a zero-initialized final layer. The shape flow, which receives the
support, uses the projection alone.

\paragraph{Point-cloud simulation examples.}
For each of the four PhysX-Mobility assets in \cref{fig:partial-pc-to-parts},
we generate a shape from 8{,}192 visible surface points sampled from a single
view. We select cuts of the voxel Ward hierarchy for the toilet ($K=4$),
drawer cabinet ($K=4$), and storage cabinet ($K=3$). For the pot, we use
the ground-truth count ($K=2$). To prepare the generated parts for MuJoCo,
we remove small disconnected mesh components, assign masses and joints,
and construct convex collision hulls. We disable collisions between parts
of the same asset for the toilet and both cabinets. For the pot, we clip the
geometry used to build the lid's collision hull and keep lid--body contact
enabled. The robot base is repositioned between tasks and stays fixed while
the arm executes each scripted motion.

% ---------------------------------------------------------------------------
\section{Training Data}
\label{supp:data}

\input{tables/training_datasets}
\cref{tab:datasets} lists the training data of the VAE and the flows.

\paragraph{Filtering and deduplication.}
The VAE trains on assets with 2 to 128 parts, at most 1.5M active voxels at
$512^3$, and at most 8M faces. The flows need no part labels and train on every
asset whose latent has at most 8{,}192 tokens. HY3D-Bench contains many
byte-identical meshes under different IDs; for the flows, we keep one asset of
each such group, which removes 25{,}676 assets.

\paragraph{Decontamination.}
PhysX-Mobility~\citep{cao2026physx} builds on PartNet-Mobility, which we train
on. Of its 2{,}024 assets, 1{,}570 share their ID and mesh with a
PartNet-Mobility training asset, and 16 more match or may match a training
asset under another ID. Removing both groups leaves 438 test assets. We also
remove the PartNet-Mobility assets that share an ID with a test asset from the
flow training data; the VAE training data contains none of them.
SimReady-Warehouse shares no IDs with our training data.

We then search the training data for geometric copies of every test asset. We
retrieve candidates by voxel occupancy and shape descriptors under all 48 axis
permutations and reflections, align each candidate to the test mesh, and
measure the surface distance in both directions. A pair is a near-duplicate if
the 95th percentile of both distances is below 1\% of the object size. The VAE
training data contains no exact copies; three PhysX-Mobility assets have
near-duplicates there, which on inspection are generic shapes such as a plain
box, and we keep them. The flow training data contains 2 exact copies and 45
near-duplicates of PhysX-Mobility assets, mostly PartNet-Mobility models
reused under other IDs. We remove these 47 assets from the generation
benchmark, leaving 406 of the 453 assets with $K_{\mathrm{GT}}\leq16$.
SimReady-Warehouse has no copies in either training set.

\section{Evaluation Protocol}
\label{supp:eval}

\paragraph{Segmentation.}
We score every method on the faces of the original benchmark mesh. Each method
first assigns a feature to every face. We encode the mesh with our VAE and
interpolate the decoded part embeddings from the three nearest voxels to each
face centroid, with inverse-distance weights. PartField averages its features
over 2,000 random points on each face, as in its released code. PartSAM samples
its encoder's triplane at the face centroid, and P$^3$-SAM takes the feature of the
nearest of 100K points sampled on the surface. All features are L2-normalized
and clustered with the face-adjacency-constrained Ward clustering of PartField:
faces that share an edge are connected, the connected components of the mesh
are chained through one face each, and one Ward merge tree is built per object,
so that every $K$ is a cut of the same tree.

For Best-$K$, each ground-truth part takes the IoU, counted in faces, of its
best-matching predicted part, so one predicted part may serve several
ground-truth parts. These IoUs are averaged over the ground-truth parts, and
each object keeps its best $K$ in the sweep. The sweep ends below
$K_{\mathrm{GT}}$ for 16 PhysX-Mobility assets and one SimReady asset. For
GT-$K$, we cut the tree of every asset at $K_{\mathrm{GT}}$ and match predicted
and ground-truth parts one-to-one with the Hungarian algorithm on IoU, so every
ground-truth part is matched to a distinct predicted part.

As in PartField's evaluation script, we average the per-object scores within
each category and then across categories. PhysX-Mobility has 38 categories, 18
of them with a single asset, and SimReady has two, with 82 assemblies and 4
carts. Averaging over objects instead leaves \methodname{} first in every column: we obtain
73.1 and 58.6 (Best-$K$ and GT-$K$) on PhysX-Mobility and 86.6 and 66.9 on
SimReady, against 71.4, 56.7, 76.0, and 55.3 for the strongest baseline,
PartSAM.

\paragraph{Generation.}
Following OmniPart~\citep{yang2025omnipart}, we evaluate
whole-object and part-level geometry using Chamfer distance
and F1 at thresholds 0.1 and 0.05, after normalizing each
complete shape to $[-0.5,0.5]^3$.
We normalize each generated and ground-truth object independently, centering
its bounding box and scaling its longest side to one. Since the methods differ
in which side of the object they place in front, we rotate each generation by
0\textdegree, 90\textdegree, 180\textdegree, and 270\textdegree{} about the
vertical axis and keep the rotation with the lowest Chamfer distance. For the
full object, we sample 100K points on each surface. The Chamfer distance is the
sum of the mean nearest-neighbor distances in both directions, and F1@$\tau$ is
the harmonic mean of the fractions of predicted and ground-truth points that lie
within $\tau$ of the other point set, for $\tau=0.1$ and $0.05$. For the parts,
we keep the normalization and rotation of the full object and sample 10K points
on every predicted and ground-truth part. We compute CD and F1 for every pair of
predicted and ground-truth parts and match the parts one-to-one with the
Hungarian algorithm on part CD. Part CD averages over the matched pairs only,
so it does not penalize missing or extra parts. Part F1 sums the F1 of the
matched pairs and divides by $\max(K_{\mathrm{pred}}, K_{\mathrm{GT}})$, so that
every missing or extra part scores zero. Every method produces an output for
all 406 test assets.

\section{Additional Quantitative Results}
\label{supp:results}

\paragraph{Part segmentation on generated meshes.}
\input{tables/generated_mesh_segmentation}
To evaluate part decomposition with geometry held fixed, we apply
PartField~\citep{liu2025partfield} to the same 406 meshes generated by
\methodname{} and compare its decomposition with our standard part readout
(\cref{tab:generated-mesh-segmentation}). All rows use the ground-truth part
count and the part-level metrics of \cref{sec:image_gen}.
PartField uses face-adjacency-constrained Ward clustering; \methodname{}
clusters its decoded voxel embeddings and applies fragment removal.
\methodname{} raises F1@0.05 from 0.4440 to 0.5108, so the advantage in part
decomposition persists when the generated surface is held fixed.

\input{tables/segmentation_area_weighted}
\paragraph{Segmentation.}
\cref{tab:seg-area} repeats \cref{tab:miou-segmentation-benchmarks}
with IoU measured in surface area rather than in faces, so that finely
tessellated regions do not dominate the score. The ranking of the four methods
is unchanged in every column.
\cref{tab:miou-segmentation-benchmarks} clusters the features of every
method with the same Ward clustering. With their own mask decoders, released
code, and default settings instead, PartSAM and P$^3$-SAM reach 58.1 and 49.1
Best-$K$ mIoU on PhysX-Mobility and 37.2 and 35.2 on SimReady, 12 to 21 points
below their results in \cref{tab:miou-segmentation-benchmarks}. On
PhysX-Mobility, both predict far more parts than the ground truth, with median counts
of 19 and 16, respectively, compared with a ground-truth median of 5. For PartSAM, we keep the best of its four NMS thresholds
per shape and, on each benchmark, the better of its raw labels and its released
cleanup.

\input{tables/segmentation_by_part_count}
\paragraph{Segmentation by part count.}
\cref{tab:seg-by-parts} splits the objects of
\cref{tab:miou-segmentation-benchmarks} by their ground-truth part count.
We average over objects rather than categories, since 30 of the 38
PhysX-Mobility categories fall entirely into one of the two subsets. On objects
with fewer than ten parts, our method leads the strongest baseline by at most
1.3 points. On objects with ten or more, it leads by 6.1 (Best-$K$) and 5.7
(GT-$K$) points on PhysX-Mobility and by 13.6 and 14.8 points on SimReady.

\input{tables/generation_per_dataset}
\paragraph{Generation per dataset.}
\cref{tab:generation-per-dataset} splits
\cref{tab:generation-full-and-part-geometry} into its 370 PhysX-Mobility
and 36 SimReady assets. \methodname leads on every metric on both benchmarks.

\input{tables/generation_part_matching}
\paragraph{Effect of unmatched parts.}
OmniPart and PartPacker infer their own part counts, so missing or extra
parts can lower their F1 scores in \cref{tab:generation-full-and-part-geometry}.
\cref{tab:generation-part-matching} scores only matched pairs. At F1@0.05,
OmniPart improves from 0.253 to 0.404 and PartPacker from 0.204 to 0.392.
\methodname still achieves the highest matched part F1 at both thresholds
(0.633 at 0.1 and 0.515 at 0.05).

\paragraph{Cost of multiple granularities.}
\methodname{} generates a shape without knowing $K$, so a new granularity
only requires another cut of the Ward hierarchy of
\cref{sec:inference}. PartCrafter~\citep{lin2026partcrafter} takes $K$
as an input to its denoiser, and OmniPart~\citep{yang2025omnipart} takes it
from the regions of its 2D part mask, so we rerun their generation stages for every new
$K$. \cref{fig:cumulative-cost} measures the resulting cost when the
decompositions $K=2,4,\ldots,16$ of the same image are requested one after
another; 16 is the largest $K$ supported by PartCrafter's released integer-count inference path.

We time 20 images drawn at random from the 406 generation test images
(18 PhysX-Mobility, 2 SimReady), after one discarded warm-up image, on a
single NVIDIA RTX 4090 (48\,GB variant) per run. Each method runs at the settings of
\cref{tab:generation-full-and-part-geometry}, with CUDA synchronization around
GPU generation. Model loading, final mesh/label export, and separately recorded
housekeeping in the timing wrappers are excluded. Input preparation, decoding, and
OmniPart's internal intermediate-file operations are included; mask construction
is excluded as described below. For
\methodname{}, the first request pays for generation (sparse structure, shape
flow, decoding, and remeshing; median 15\,s) and for building the hierarchy
(median 54\,s, using four CPU threads), and every request pays for one cut, including the
face labels and fragment removal (3.6\,s). Other numerical readout steps use one
CPU thread, and our sparse-structure models remain resident on the GPU.
For the baselines, every request
pays for a full run, except for the stages that do not depend on $K$, which
are counted once: PartCrafter's image preprocessing, and OmniPart's sparse
structure, which depends only on the image.
These cumulative curves are constructed from measured stage times, crediting
the baselines with reuse of the image-only stages. OmniPart obtains its mask from
SAM~\citep{kirillov2023segment}, which cannot be asked for a given number of
regions. We therefore replace SAM with a $K$-region partition of the
foreground, by k-means on the pixel coordinates, and exclude its time.
OmniPart's box planner does not always return
$K$ parts (between 8 and 46 at $K=16$, median 17.5); \methodname{} always
does, and PartCrafter does on all but two of its 160 requests, which return
one part fewer.

The launcher checks that the GPU is idle before each worker and polls for
competing GPU processes during execution. We repeat the experiment
three times and take, for every image and stage, the median over the three
runs. Cumulative costs are formed per asset before taking the median and
interquartile range across assets. Between runs, the range divided by the
median time of a baseline configuration or of our generation is at most
about 6\% (median over images), except for PartCrafter at $K=10$ and $K=12$
(24\% and 8\%, rounded).
We build the hierarchy on a CPU
shared with other jobs. The median build time varies from 53\,s to 59\,s
between runs. For one OmniPart case at $K=10$, we bypass a sparse-convolution
indexing limit using an equivalent computation split across input channels,
and rerun its timing on the same GPU.

At the first requested granularity ($K=2$), \methodname{} is the slowest of the three methods
(72\,s, against 25\,s for PartCrafter and 44\,s for OmniPart), because
building the hierarchy dominates its cost. Every further granularity then
costs \methodname{} one cut, while the baselines rerun their $K$-dependent
generation stages. \methodname{} has the lowest median cumulative cost from
the third request onward. After all eight requests, its median cumulative
cost is 97\,s per asset, against 432\,s for OmniPart
($4.4\times$) and 785\,s for PartCrafter ($8.1\times$). PartCrafter's cost
also grows within each run, from 25\,s at $K=2$ to 174\,s at $K=16$, since it
generates one set of tokens per part.

\input{tables/generation_partobjaverse}
\input{tables/segmentation_partobjaverse}
\paragraph{PartObjaverse-Tiny.}
PartObjaverse-Tiny~\citep{yang2024sampart3d} contains 200 Objaverse objects
whose parts are annotated by meaning, so a part need not be a separate piece of
the mesh, unlike in PhysX-Mobility and SimReady.
\cref{tab:generation-pot} compares \methodname{} with TRELLIS.2 +
PartField, which shares our TRELLIS.2 backbone, under the protocol of
\cref{tab:generation-full-and-part-geometry}. TRELLIS.2 + PartField
generates more accurate full objects, and the two methods are close on the
parts, where \methodname{} is slightly ahead on all three metrics. Several of
our training datasets are built from Objaverse, and 100 of the 200 objects
appear in them. On the remaining 100, the lead of \methodname{} on the parts
grows to 0.024 in F1@0.1 and 0.019 in F1@0.05.
\cref{tab:seg-pot} repeats the segmentation comparison of
\cref{tab:miou-segmentation-benchmarks} on PartObjaverse-Tiny.
\methodname{} again achieves the highest Best-$K$ and GT-$K$ mIoU, but by 0.3
to 1.5 points rather than the 2.5 and 15.9 GT-$K$ points on PhysX-Mobility and
SimReady, since parts annotated by meaning are less tied to the physical
components our training data provides. The lead grows on the 100 objects that
do not appear in our training data.

\section{Additional Qualitative Results}
\label{supp:qualitative}

\input{figures/seg_qualitative}
\paragraph{Part segmentation.}
\cref{fig:seg-qualitative} shows the segmentations discussed in
\cref{sec:seg-comparison}.

%% file: tables/readout_ablation.tex
% !TeX root = ../main.tex
\begin{table}[ht]
\centering
\setlength{\tabcolsep}{5pt}
\caption{\textbf{Voxel vs.\ face clustering.} Part-level geometry of the
generations of \cref{tab:generation-full-and-part-geometry} on the 406
test assets, clustered at $K_{\mathrm{GT}}$ on the faces
(\cref{sec:seg-comparison}) or on the voxels
(\cref{sec:inference}), with or without fragment removal. Bold: best
setting per method. $^\dagger$: setting reported in
\cref{tab:generation-full-and-part-geometry}.}
\label{tab:readout}
\begin{tabularx}{\columnwidth}{@{}X*{3}{c}@{}}
\toprule
Clustering & CD $\downarrow$ & F1@0.1 $\uparrow$ & F1@0.05 $\uparrow$ \\
\midrule
\multicolumn{4}{@{}l}{\emph{TRELLIS.2 + PartField}} \\
Face clustering$^\dagger$   & \textbf{0.2789} & \textbf{0.5636} & \textbf{0.4379} \\
Voxel clustering            & 0.2870 & 0.5538 & 0.4291 \\
\quad + fragment removal    & 0.2846 & 0.5563 & 0.4320 \\
\midrule
\multicolumn{4}{@{}l}{\emph{Ours}} \\
Face clustering             & 0.2452 & 0.6125 & 0.4995 \\
Voxel clustering            & \textbf{0.2343} & \textbf{0.6381} & \textbf{0.5210} \\
\quad + fragment removal$^\dagger$ & 0.2363 & 0.6327 & 0.5150 \\
\bottomrule
\end{tabularx}
\end{table}

%% file: figures/training_algo.tex
\begin{figure}[t]
    \centering
    \includegraphics[width=\linewidth]{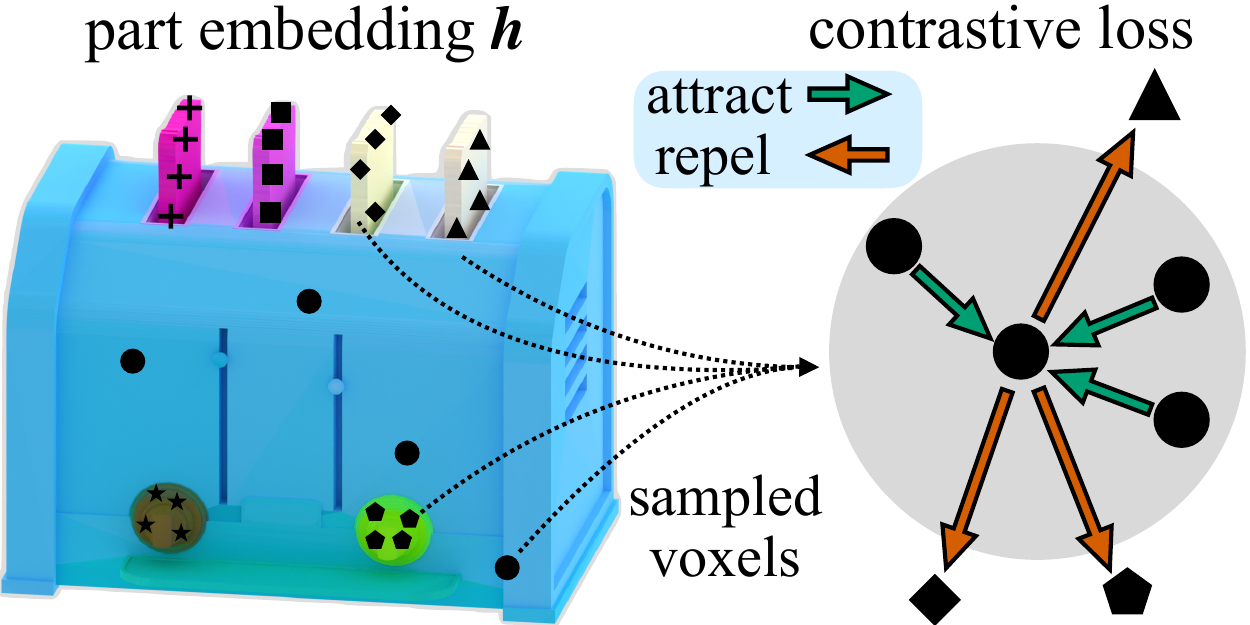}
    \caption{\textbf{Contrastive training of the part embeddings.} For each
    object, we weight each voxel by the inverse size of its part during sampling. Embeddings of voxels
    on the same part are pulled together, and those on different parts are
    pushed apart.}
    \label{fig:training-objective}
\end{figure}

%% file: tables/training_hyperparameters.tex
% !TeX root = ../main.tex
\begin{table}[t]
    \centering
    \small
    \setlength{\tabcolsep}{3pt}
    \caption{\textbf{Training stages.} SS: sparse structure. Batch: global
    batch size. The VAE and the image flows start from the corresponding
    TRELLIS.2 models, the second image SS stage from the first, and each
    point-cloud flow from its image counterpart. We use the EMA weights at the
    listed step.}
    \label{tab:hyperparameters}
    \begin{tabularx}{\columnwidth}{@{}Xrcr@{}}
        \toprule
        Stage & Steps & Batch & LR \\
        \midrule
        VAE & 100K & 32 & $1\times10^{-4}$ \\
        SS flow, image (1) & 150K & 64 & $1\times10^{-4}$ \\
        SS flow, image (2) & 50K & 64 & $5\times10^{-5}$ \\
        Shape flow, image & 250K & 32 & $5\times10^{-5}$ \\
        SS flow, point cloud & 40K & 32 & $5\times10^{-5}$ \\
        Shape flow, point cloud & 40K & 32 & $5\times10^{-5}$ \\
        \bottomrule
    \end{tabularx}
\end{table}

%% file: tables/training_datasets.tex
% !TeX root = ../main.tex
\begin{table}[t]
    \centering
    \small
    \setlength{\tabcolsep}{2pt}
    \caption{\textbf{Training datasets.} Labels: source of the part labels,
    either articulation links, manual mesh-face annotations, or connected components.
    WorldSimReady-Home assets without joints use their top-level USD groups.
    VAE, Flows: number of training assets. Parts: mean and maximum number of
    parts per VAE training asset.}
    \label{tab:datasets}
    \begin{tabularx}{\columnwidth}{@{}lXrrr@{}}
        \toprule
        Dataset & Labels & VAE & Parts & Flows \\
        \midrule
        Artiverse          & Links      & 2{,}079   & 10.3/118 & 3{,}113   \\
        Articraft          & Links      & 8{,}468   & 5.0/107  & 9{,}751   \\
        PartNet-Mobility   & Links      & 1{,}841   & 6.4/116  & 1{,}883   \\
        ArtVIP             & Links      & 292       & 7.0/104  & 293       \\
        GRScenes           & Links      & 1{,}840   & 3.1/28   & 3{,}408   \\
        WorldSimReady-Home & Links      & 1{,}899   & 6.5/39   & 3{,}635   \\
        PartVerse-XL       & Human      & 29{,}498  & 9.1/119  & 31{,}563  \\
        PartNeXt           & Human      & 19{,}903  & 12.7/128 & 21{,}853  \\
        HY3D-Bench         & Components & 182{,}768 & 13.7/50  & 186{,}014 \\
        3DCoMPaT++         & --         & --        & --         & 8{,}643   \\
        In-house indoor    & --         & --        & --         & 19{,}244  \\
        \midrule
        Total              &            & 248{,}588 & 12.5/128 & 289{,}400 \\
        \bottomrule
    \end{tabularx}
\end{table}

%% file: tables/generated_mesh_segmentation.tex
\begin{table}[t]
    \centering
    \small
    \setlength{\tabcolsep}{4pt}
    \caption{\textbf{Part segmentation on generated meshes.} All rows partition
    the same 406 meshes generated by \methodname{} at $K_{\mathrm{GT}}$.
    Scores average the original evaluation and one rerun with the same
    checkpoints and sampling seed. Bold: best score per column.}
    \label{tab:generated-mesh-segmentation}
    \begin{tabularx}{\columnwidth}{@{}X*{3}{c}@{}}
        \toprule
        Variants & CD $\downarrow$ & F1@0.1 $\uparrow$ & F1@0.05 $\uparrow$ \\
        \midrule
        Our mesh + PartField & 0.2769 & 0.5661 & 0.4440 \\
        Ours & \textbf{0.2378} & \textbf{0.6289} & \textbf{0.5108} \\
        \bottomrule
    \end{tabularx}
\end{table}

%% file: tables/segmentation_area_weighted.tex
% !TeX root = ../main.tex
\begin{table}[t]
    \centering
    \small
    \setlength{\tabcolsep}{4pt}
    \caption{\textbf{Area-weighted segmentation.}
    \cref{tab:miou-segmentation-benchmarks} with IoU measured in surface
    area instead of face count (mIoU, \%).}
    \label{tab:seg-area}
    \begin{tabularx}{\columnwidth}{@{}X*{4}{c}@{}}
        \toprule
        & \multicolumn{2}{c}{PhysX-Mobility} & \multicolumn{2}{c}{SimReady} \\
        \cmidrule(lr){2-3}\cmidrule(lr){4-5}
        Method & Best-$K$ & GT-$K$ & Best-$K$ & GT-$K$ \\
        \midrule
        PartField & 76.11 & \underline{64.73} & 55.38 & 37.31 \\
        PartSAM   & \underline{76.33} & 62.02 & \underline{56.86} & \underline{38.61} \\
        P$^3$-SAM    & 72.85 & 60.35 & 50.68 & 32.21 \\
        Ours      & \textbf{78.04} & \textbf{65.86} & \textbf{69.43} & \textbf{53.81} \\
        \bottomrule
    \end{tabularx}
\end{table}

%% file: tables/segmentation_by_part_count.tex
% !TeX root = ../main.tex
\begin{table}[t]
    \centering
    \small
    \setlength{\tabcolsep}{4pt}
    \caption{\textbf{Segmentation by part count.}
    \cref{tab:miou-segmentation-benchmarks} split by the ground-truth part
    count of each object, averaged over objects (mIoU, \%).}
    \label{tab:seg-by-parts}
    \begin{tabularx}{\columnwidth}{@{}X*{4}{c}@{}}
        \toprule
        & \multicolumn{2}{c}{PhysX-Mobility} & \multicolumn{2}{c}{SimReady} \\
        \cmidrule(lr){2-3}\cmidrule(lr){4-5}
        Parts & $<10$ & $\geq10$ & $<10$ & $\geq10$ \\
        Objects & 382 & 56 & 20 & 66 \\
        \midrule
        \multicolumn{5}{@{}l}{\emph{Best-$K$}} \\
        PartField & 75.20 & 40.64 & 93.59 & 68.68 \\
        PartSAM   & \underline{75.71} & \underline{42.02} & \underline{95.09} & \underline{70.22} \\
        P$^3$-SAM    & 67.76 & 37.37 & 76.82 & 56.34 \\
        Ours      & \textbf{76.80} & \textbf{48.15} & \textbf{95.69} & \textbf{83.84} \\
        \midrule
        \multicolumn{5}{@{}l}{\emph{GT-$K$}} \\
        PartField & 60.17 & \underline{30.75} & 83.08 & 44.62 \\
        PartSAM   & \underline{60.50} & 30.56 & \underline{86.41} & \underline{45.91} \\
        P$^3$-SAM    & 51.79 & 25.75 & 58.78 & 34.73 \\
        Ours      & \textbf{61.80} & \textbf{36.48} & \textbf{87.24} & \textbf{60.75} \\
        \bottomrule
    \end{tabularx}
\end{table}

%% file: tables/generation_per_dataset.tex
% !TeX root = ../main.tex
\begin{table*}[t]
    \centering
    \setlength{\tabcolsep}{5pt}
    \caption{\textbf{Generation per benchmark.} \cref{tab:generation-full-and-part-geometry}
    split into its PhysX-Mobility and SimReady assets.}
    \label{tab:generation-per-dataset}
    \begin{tabularx}{\textwidth}{@{}l*{6}{>{\centering\arraybackslash}X}@{}}
        \toprule
        & \multicolumn{3}{c}{Full-object geometry}
        & \multicolumn{3}{c}{Part-level geometry} \\
        \cmidrule(lr){2-4}\cmidrule(lr){5-7}
        Method & CD $\downarrow$ & F1@0.1 $\uparrow$ & F1@0.05 $\uparrow$
        & CD $\downarrow$ & F1@0.1 $\uparrow$ & F1@0.05 $\uparrow$ \\
        \midrule
        \multicolumn{7}{@{}l}{\emph{PhysX-Mobility (370 assets)}} \\
        PartCrafter           & 0.1109 & 0.8109 & 0.5778 & 0.3678 & 0.3479 & 0.1988 \\
        PartPacker            & 0.0712 & 0.9164 & 0.7555 & 0.2689 & 0.2844 & 0.2017 \\
        OmniPart              & 0.0863 & 0.8818 & 0.7064 & \underline{0.2521} & 0.3587 & 0.2438 \\
        TRELLIS.2 + PartField & \underline{0.0523} & \underline{0.9511} & \underline{0.8575}
                              & 0.2920 & \underline{0.5453} & \underline{0.4175} \\
        Ours                  & \textbf{0.0475} & \textbf{0.9638} & \textbf{0.8785}
                              & \textbf{0.2475} & \textbf{0.6157} & \textbf{0.4969} \\
        \midrule
        \multicolumn{7}{@{}l}{\emph{SimReady (36 assets)}} \\
        PartCrafter           & 0.1113 & 0.8041 & 0.6161 & 0.2871 & 0.4606 & 0.2813 \\
        PartPacker            & 0.0499 & 0.9639 & 0.8727 & 0.1766 & 0.2952 & 0.2293 \\
        OmniPart              & 0.0590 & 0.9362 & 0.8424 & \underline{0.1375} & 0.4386 & 0.3511 \\
        TRELLIS.2 + PartField & \underline{0.0354} & \underline{0.9773} & \underline{0.9447}
                              & 0.1441 & \underline{0.7514} & \underline{0.6474} \\
        Ours                  & \textbf{0.0340} & \textbf{0.9825} & \textbf{0.9521}
                              & \textbf{0.1213} & \textbf{0.8067} & \textbf{0.7003} \\
        \bottomrule
    \end{tabularx}
\end{table*}

%% file: tables/generation_part_matching.tex
% !TeX root = ../main.tex
\begin{table}[t]
    \centering
    \caption{\textbf{Matched part F1 for single-image generation.}
    We average F1 over Hungarian-matched part pairs within each asset,
    then over the 406 test assets.}
    \label{tab:generation-part-matching}
    \small
    \begin{tabular}{@{}lcc@{}}
        \toprule
        Method & F1@0.10 $\uparrow$ & F1@0.05 $\uparrow$ \\
        \midrule
        PartCrafter           & 0.3600 & 0.2073 \\
        PartPacker            & 0.5551 & 0.3922 \\
        OmniPart              & \underline{0.5800} & 0.4044 \\
        TRELLIS.2 + PartField & 0.5636 & \underline{0.4379} \\
        Ours                  & \textbf{0.6327} & \textbf{0.5150} \\
        \bottomrule
    \end{tabular}
\end{table}

%% file: tables/generation_partobjaverse.tex
% !TeX root = ../main.tex
\begin{table*}[t]
    \centering
    \setlength{\tabcolsep}{5pt}
    \caption{\textbf{Generation on PartObjaverse-Tiny.} The metrics of
    \cref{tab:generation-full-and-part-geometry}.}
    \label{tab:generation-pot}
    \begin{tabularx}{\textwidth}{@{}l*{6}{>{\centering\arraybackslash}X}@{}}
        \toprule
        & \multicolumn{3}{c}{Full-object geometry}
        & \multicolumn{3}{c}{Part-level geometry} \\
        \cmidrule(lr){2-4}\cmidrule(lr){5-7}
        Method & CD $\downarrow$ & F1@0.1 $\uparrow$ & F1@0.05 $\uparrow$
        & CD $\downarrow$ & F1@0.1 $\uparrow$ & F1@0.05 $\uparrow$ \\
        \midrule
        \multicolumn{7}{@{}l}{\emph{All 200 assets}} \\
        TRELLIS.2 + PartField & \textbf{0.0391} & \textbf{0.9781} & \textbf{0.9121}
                              & 0.1918 & 0.6182 & 0.4679 \\
        Ours                  & 0.0460 & 0.9668 & 0.8808
                              & \textbf{0.1894} & \textbf{0.6279} & \textbf{0.4745} \\
        \midrule
        \multicolumn{7}{@{}l}{\emph{100 assets not in our training data}} \\
        TRELLIS.2 + PartField & \textbf{0.0417} & \textbf{0.9726} & \textbf{0.9060}
                              & 0.2011 & 0.6016 & 0.4521 \\
        Ours                  & 0.0479 & 0.9616 & 0.8775
                              & \textbf{0.1905} & \textbf{0.6260} & \textbf{0.4713} \\
        \bottomrule
    \end{tabularx}
\end{table*}

%% file: tables/segmentation_partobjaverse.tex
% !TeX root = ../main.tex
\begin{table*}[t]
    \centering
    \small
    \setlength{\tabcolsep}{4pt}
    \caption{\textbf{Segmentation on PartObjaverse-Tiny.} mIoU (\%) as in
    \cref{tab:miou-segmentation-benchmarks}, on all 200 objects and on the
    100 that do not appear in our training data. Best-$K$ searches
    $K=2,\ldots,19$.}
    \label{tab:seg-pot}
    \begin{tabularx}{\textwidth}{@{}X*{4}{>{\centering\arraybackslash}X}@{}}
        \toprule
        & \multicolumn{2}{c}{All 200} & \multicolumn{2}{c}{Not in our data (100)} \\
        \cmidrule(lr){2-3}\cmidrule(lr){4-5}
        Method & Best-$K$ $\uparrow$ & GT-$K$ $\uparrow$
        & Best-$K$ $\uparrow$ & GT-$K$ $\uparrow$ \\
        \midrule
        PartField & 79.11 & \underline{65.94} & 79.72 & \underline{66.34} \\
        PartSAM   & \underline{79.32} & 64.98 & \underline{79.93} & 65.46 \\
        P$^3$-SAM    & 75.02 & 59.07 & 75.08 & 58.48 \\
        Ours      & \textbf{80.23} & \textbf{66.20} & \textbf{81.21} & \textbf{67.81} \\
        \bottomrule
    \end{tabularx}
\end{table*}

%% file: figures/seg_qualitative.tex
% !TeX root = ../main.tex
% Qualitative segmentation comparison for the supplement.
\begin{figure*}[t]
    \centering
    \includegraphics[width=\textwidth]{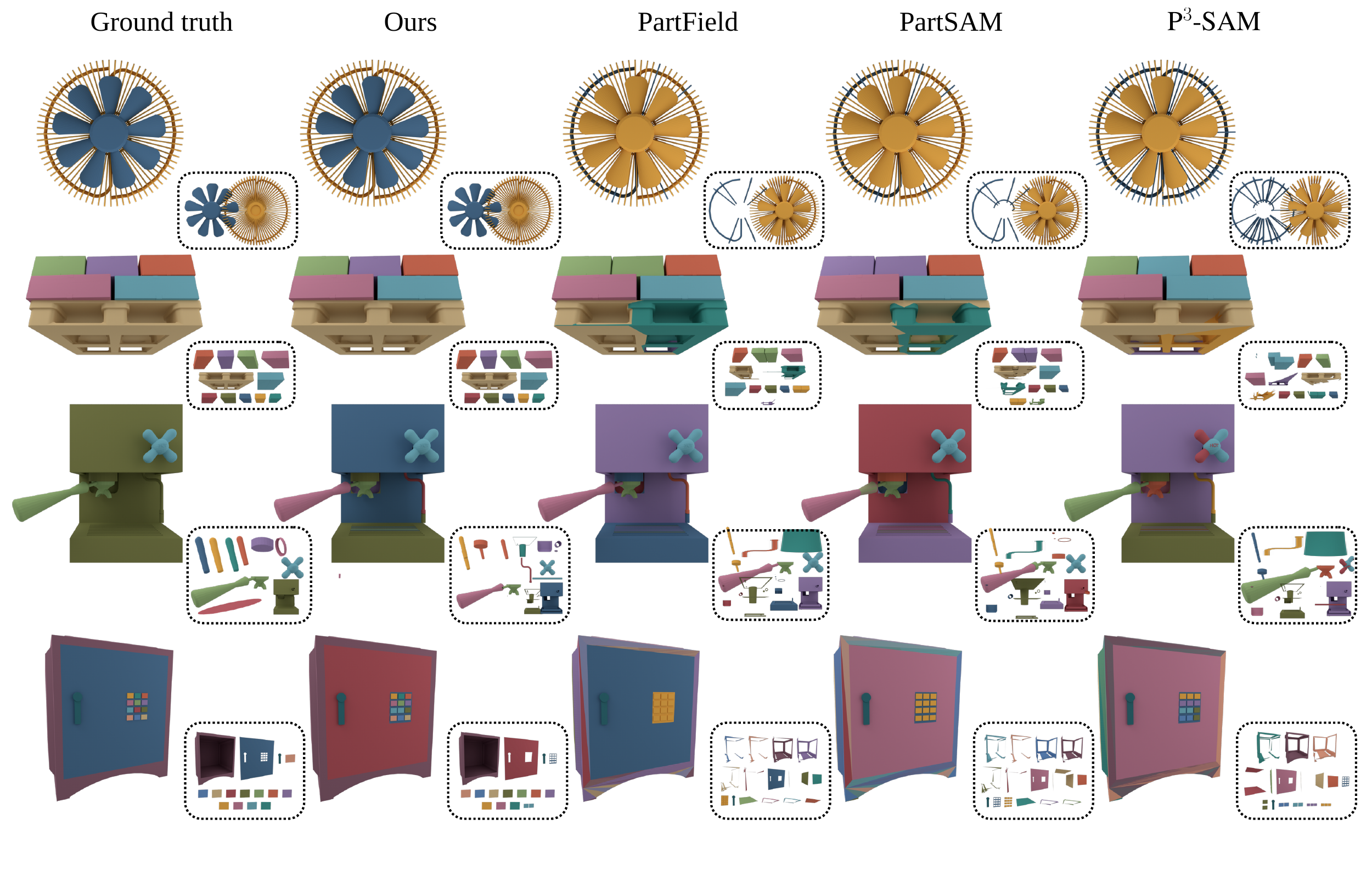}
    \caption{\textbf{Class-agnostic segmentation.} Decompositions on
    PhysX-Mobility and SimReady at the ground-truth part count, for the methods
    of \cref{tab:miou-segmentation-benchmarks}. Dashed insets show exploded
    views.}
    \label{fig:seg-qualitative}
\end{figure*}